\documentclass{article}
\PassOptionsToPackage{table}{xcolor}
\usepackage{iclr2027_conference,times}
\usepackage[utf8]{inputenc}
\usepackage[T1]{fontenc}
\usepackage{amsmath,amsfonts}
\usepackage{hyperref}
\usepackage{url}
\usepackage{booktabs,array}
\usepackage{nicefrac}
\usepackage{microtype}
\usepackage[table]{xcolor}
\usepackage{graphicx}
\usepackage{multirow}
\usepackage{subcaption}
\usepackage{xspace}

\newcommand{\autoflow}{AutoFlow\xspace}
\title{AutoFlow: Autoregressive Normalizing Flows for Next Vector Prediction}
\author{%
  Zirui Zhang \quad Litao Liu \quad Zilin Yuan \quad
  \textbf{Jingjin Yu \quad Lijun Yu$^{\dagger}$ \quad Chengzhi Mao$^{\dagger}$}\\[3pt]
  Rutgers University\\
  \small\normalfont\{zirui.zhang, litao.liu, zilin.yuan, jingjin.yu, lijun.yu, chengzhi.mao\}@rutgers.edu\\[4pt]
  \small\textbf{Project page}\quad\url{https://zirui00.github.io/AutoFlow-Project-Page/}%
}
\iclrfinalcopy
\usepackage{xcolor}

\colorlet{rebuttalblue}{black}

\begin{document}
\maketitle
\begingroup
  \renewcommand{\thefootnote}{\ensuremath{\dagger}}
  \footnotetext{Equal Advising.}
\endgroup
\suppressfloats[t]
\begin{abstract}
Next-token prediction gives language models a simple interface for both understanding and generation. Extending this idea to continuous signals such as images and robot actions is challenging because these signals are continuous vectors rather than discrete tokens. We introduce \autoflow, a framework for next-vector prediction in autoregressive foundation models. Our key idea is to equip a language model with a conditional normalizing flow head that predicts the next continuous vector while leaving the autoregressive backbone unchanged. We find that this simple formulation better connects generation and understanding than diffusion-based alternatives: models trained for image generation transfer more effectively to visual understanding, while also supporting interleaved image--text reasoning and robot action prediction. \autoflow further generates continuous outputs in a single forward evaluation and provides their likelihood directly. Our results suggest that next-vector prediction via \autoflow is a simple and effective formulation for joint autoregressive modeling of discrete and continuous data, which provides a new path towards omnimodal generative models.

\end{abstract}

\section{Introduction}
\label{sec:intro}

\begin{figure}[t]
\centering
\includegraphics[width=0.99\linewidth]{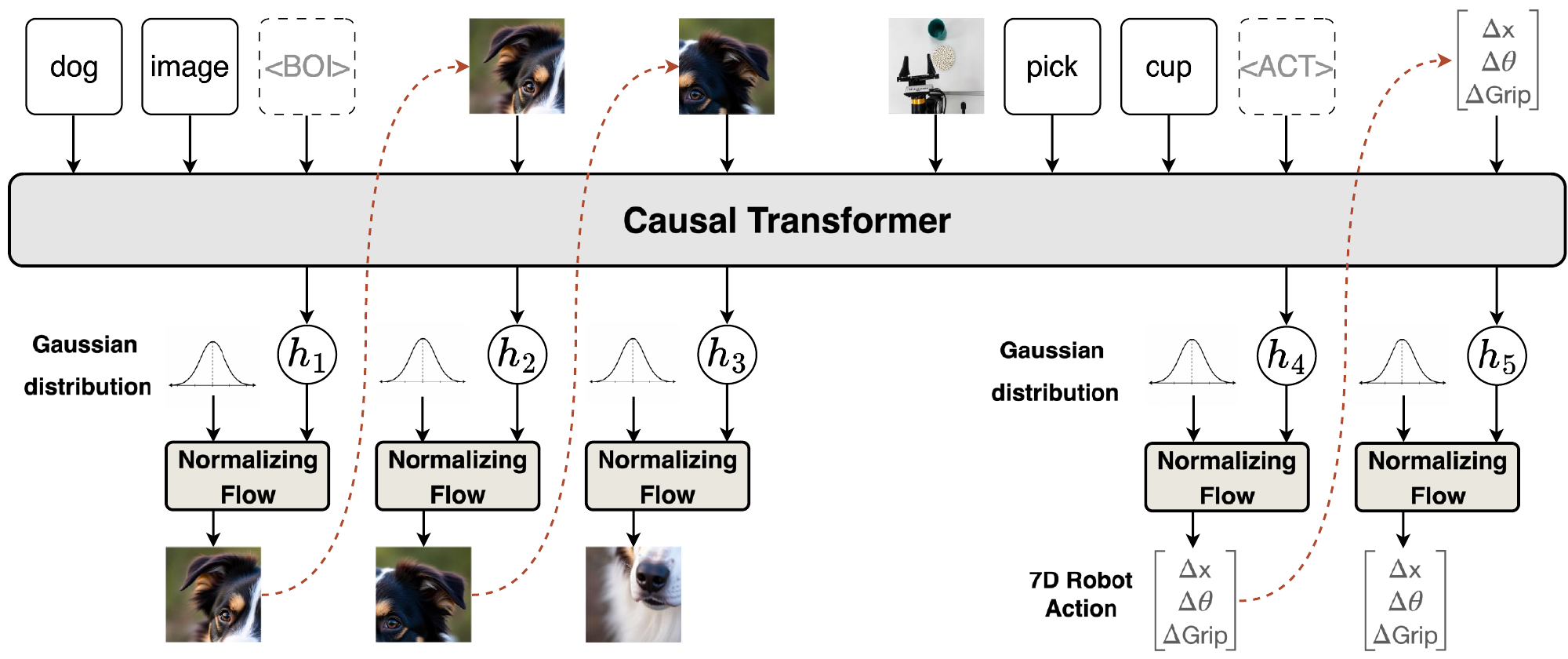}
\caption{
Overview of our proposed \autoflow for next-vector prediction.
A causal Transformer produces conditioning representations $h_t$ from the current context.
For image generation, the flow head maps Gaussian noise and $h_t$ to continuous image latents.
For VLA policy learning, the same head predicts continuous robot action chunks from instruction and state context.
Generated continuous tokens are fed back into the autoregressive context for subsequent prediction.
}
\label{fig:method_overview}
\end{figure}

Large language models learn to both understand and generate text through a simple objective: predicting the next token~\citep{brown2020language,touvron2023llama,achiam2023gpt}. But much of our world that foundation models must reason about is not made of discrete tokens. Images, video, and robot actions are continuous signals, and models increasingly need to both understand and generate them~\citep{team2023gemini,brohan2023rt,kim2024openvla,team2024octo,black2026pi0visionlanguageactionflowmodel}. This raises a natural question: can the same predictive principle extend beyond language? In particular, can predicting the next continuous signal teach a model not only how to generate it, but also how to understand it? We study this problem as \emph{next-vector prediction}.

A large body of work studied how to unify the generation of text and other continuous signals. One direction converts continuous signals into discrete tokens~\citep{van2017neural,team2024chameleon,wang2024emu3,wu2025janus}, allowing them to reuse next-token prediction at the cost of compressing fine-grained information into a finite codebook. Another direction keeps the outputs continuous and adds diffusion-style prediction to an autoregressive model, either through a separate continuous head or by involving the shared backbone in denoising~\citep{li2024autoregressive,zhou2025transfusion,xie2025show,deng2025emerging}. These approaches make continuous generation possible, but they do not necessarily make generation useful for understanding. In many systems, generation and perception still rely on different objectives or even different visual representations~\citep{chen2025janus,deng2025emerging}. One central challenge is therefore not simply how to generate continuous signals, but how to make generation train representations that are also useful for understanding.

We begin by examining why diffusion training may not provide this connection. Diffusion learns generation by reconstructing targets from corrupted observations~\citep{ho2020denoising,lipman2022flow, chen2024diffusion}. This creates a mismatch between generation and understanding: generation is learned from noisy inputs, while understanding operates on clean observations. The prediction problem also changes substantially with the noise level, ranging from highly ambiguous targets at high noise, to nearly revealed targets at low noise. We therefore seek a next-vector objective that learns directly from clean continuous targets while still modeling their full conditional distribution.

We introduce \autoflow, a simple alternative for next-vector prediction, see Figure~\ref{fig:method_overview}. Instead of discretizing the target or training the model to denoise corrupted targets, \autoflow attaches a conditional normalizing-flow head to an otherwise unchanged autoregressive language model. The key idea is to model the distribution of the next continuous vector directly, conditioned on the autoregressive representation. Unlike diffusion, this objective learns from the observed target without corrupting it, allowing generation to train the same backbone used for understanding. Because the mapping is invertible, \autoflow also provides exact conditional likelihood and generates a continuous prediction in a single forward evaluation rather than through iterative denoising.

Empirical results show that \autoflow more effectively connects continuous generation and understanding. After image-generation training, \autoflow improves downstream visual understanding over diffusion-based alternatives by an average of 4.4 points across eight tasks. Our analysis provides evidence for this transfer: \autoflow produces more stable gradients, relies more strongly on the autoregressive context, and better aligns the learning signals for generation and understanding. Beyond representation transfer, \autoflow also improves interleaved image--text reasoning; for example, it reaches 38.8\% accuracy versus 30.8\% for the strongest diffusion baseline on spatial navigation, using a single sampling step. For image generation, \autoflow reaches strong visual quality in one forward evaluation, while diffusion-based alternatives require multiple sampling steps to reach comparable quality. This efficiency matters when predictions must be made repeatedly or under tight latency constraints. On real-robot tasks, \autoflow achieves 66.7\% average success compared with 40.0\% for the strongest baseline, while using a smaller prediction head and a single sampling step.

\section{Related Work}
\textbf{Normalizing flows.}
Normalizing flows model continuous distributions through invertible transformations, enabling sampling and likelihood evaluation via the change-of-variables formula~\citep{dinh2014nice,dinh2016density,papamakarios2021normalizing}. Coupling and autoregressive constructions offer tractable Jacobians with different sampling--density evaluation trade-offs~\citep{kingma2016improved,papamakarios2017masked,kingma2018glow}; subsequent work improves expressivity through dequantization, residual blocks, and splines~\citep{ho2019flow++,chen2019residual,durkan2019neural}. Recent Transformer-based and latent-space flows scale this approach to image synthesis~\citep{zhai2024normalizing,gu2026starflow}. JetFormer replaces the VAE image encoder/decoder with a normalizing flow jointly trained with an autoregressive Transformer, whose Gaussian-mixture prediction head models continuous image tokens~\citep{tschannen2025jetformer}.
{\color{rebuttalblue}
NinA~\citep{tarasov2025nina} employs a normalizing-flow action expert for one-shot VLA action prediction.
}
We build on conditional flows, which model output distributions given an external signal~\citep{trippe2018conditional,ardizzone2019guided,winkler2019learning}. Rather than using a flow as the image encoder/decoder or main generative backbone, \autoflow attaches it as a continuous-output head to an autoregressive foundation model. The backbone supplies the conditioning state, and the head learns from the multimodal continuous targets with a direct likelihood gradient.
{\color{rebuttalblue}
Unlike modality-specific applications, \autoflow provides a unified next-vector prediction interface for images and actions within an autoregressive framework.
}

\textbf{Unified autoregressive multimodal models.}
One approach converts images into discrete tokens and trains an autoregressive model over mixed text--image sequences. VQ-VAE and VQGAN provide codebook-based visual representations~\citep{van2017neural,esser2021taming}, while Chameleon, Emu3, and Janus extend this paradigm to unified visual understanding and generation~\citep{team2024chameleon,wang2024emu3,wu2025janus}. However, finite codebooks constrain the precision of continuous visual signals. Continuous-output models avoid vector quantization: MAR predicts image latents with a diffusion loss~\citep{li2024autoregressive}, and other unified architectures combine autoregressive language modeling with diffusion-style image generation, sometimes involving the shared backbone directly in denoising~\citep{zhou2025transfusion,xie2025show,deng2025emerging}. These models retain denoising objectives and iterative continuous sampling. \autoflow instead uses a conditional normalizing-flow head for continuous images and actions, preserving the backbone's autoregressive role while enabling exact latent likelihood and direct flow sampling. We study the resulting training interface through downstream transfer and matched-batch optimization diagnostics.

\section{Method}
\label{sec:method}

\subsection{Autoregressive Modeling Beyond Discrete Tokens}
\label{sec:ar_formulation}

Our goal is to extend autoregressive modeling from discrete tokens to native continuous signals, such as images or robotic actions. Let $\mathbf{s}=(s_1,\ldots,s_T)$ be a multimodal sequence, where each element is either a language token $x_t\in\mathcal{V}$ or a continuous signal $y_t\in\mathbb{R}^d$. We model the sequence left-to-right as $p(\mathbf{s})=\prod_t p(s_t\mid s_{<t})$.

Given the previous context $s_{\leq t}$, a causal transformer produces an autoregressive state $h_t$. The next-element distribution is defined by the modality of the target:
\begin{equation}
    p(s_{t+1}\mid s_{\leq t}) =
    \begin{cases}
        p_\theta(x_{t+1}\mid h_t), & x_{t+1}\in\mathcal{V}, \\
        p_\psi(y_{t+1}\mid h_t), & y_{t+1}\in\mathbb{R}^d .
    \end{cases}
    \label{eq:unified_next_prediction}
\end{equation}

For language, $p_\theta$ is the standard categorical distribution over the vocabulary. The central challenge lies in parameterizing the continuous distribution $p_\psi(y_{t+1}\mid h_t)$ such that it is expressive, efficient, and seamlessly aligns with the training of the shared autoregressive backbone.

\textbf{The Bottleneck of Diffusion for Continuous Prediction.}
\label{sec:diffusion_bottleneck}
Recent approaches attempt to parameterize this continuous distribution using diffusion models. Methods like Transfusion~\citep{zhou2025transfusion} or Bagel~\citep{deng2025emerging} interleave a bidirectional diffusion process directly into the autoregressive (AR) backbone. However, this fundamentally alters the architecture, requiring extensive retraining and specialized routing, like Mixture of Experts~\citep{tong2026beyond} and Mixture of Transformers~\citep{deng2025emerging, agarwal2026cosmos}. When adapting existing large language models (LLMs), this heavy modification can induce catastrophic forgetting.

A more lightweight alternative attaches a conditional diffusion head to a frozen or minimally modified AR transformer~\citep{li2024autoregressive, ma2025janusflow}. Given a continuous target $y$, diffusion constructs a noisy variant $y_\tau = \alpha_\tau y + \sigma_\tau \epsilon$, where $\epsilon \sim \mathcal{N}(0,I)$, and trains a network to denoise it conditioned on the AR state $h_t$:
\begin{equation}
    \mathcal{L}_{\mathrm{diff}}
    =
    \mathbb{E}_{y,\epsilon,\tau}
    \left[
        \left\|
            \epsilon - \epsilon_\psi(y_\tau,\tau,h_t)
        \right\|_2^2
    \right].
    \label{eq:diffusion_loss}
\end{equation}

While this preserves the autoregressive architecture, it creates a difficult learning problem for the shared representation. Diffusion conditions generation on a corrupted target $y_\tau$, whereas understanding operates on clean observations. Moreover, the denoising objective creates a \emph{lose-lose situation} for learning from generation. At high noise levels, much of the target is hidden, making the prediction highly uncertain. At low noise levels, much of the target is already revealed, allowing the denoiser to solve the task with limited dependence on the autoregressive context $h_t$. In either case, the signal passed back to the shared backbone can be weaker than the direct supervision we would like from next-vector prediction.
Our goal is therefore to model the full conditional distribution $p(y_{t+1}\mid h_t)$ directly from the clean target, without introducing a noise-conditioned reconstruction problem.

\subsection{Conditional Normalizing Flows for Continuous Prediction}
\label{sec:flow_head}
\begin{figure}[t]
\centering
\includegraphics[width=\linewidth]{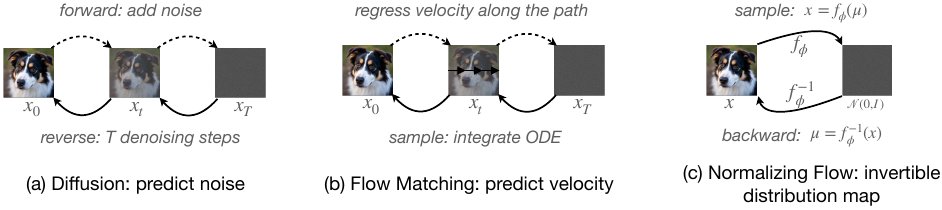}
\caption{
Comparison of three continuous-generation objectives.
Diffusion models learn to predict noise and generate samples through iterative denoising.
Flow matching models learn a velocity field along a path between data and noise and generate samples by integrating an ODE.
Normalizing flows learn an invertible distribution map between a base density and the data distribution, enabling both likelihood evaluation and one-step sampling.
}
\label{fig:diffusion_fm_nf_comparison}
\end{figure}
This observation suggests a different interface for continuous prediction: rather than learning to recover the target from corruption, we directly model its conditional distribution from the autoregressive state. The key advantage of a normalizing flow is invertibility: although generation maps noise to a clean continuous output, training can run the same mapping in reverse, from the clean target to a simple Gaussian distribution. We implement this with a conditional normalizing flow head module while leaving the autoregressive backbone unchanged.

 Given an autoregressive state $h_t$, the flow learns an invertible mapping
$y=T_\psi(u;h_t)$
from a simple base distribution $u\sim p_0(u)$ to the distribution of the next continuous vector. For simplicity, we use a standard channel-wise affine coupling~\citep{dinh2016density, kingma2018glow}:
\begin{equation}
\begin{aligned}
    \relax [u_a, u_b] &= \operatorname{split}_c(u), \qquad y_a = u_a, 
    \qquad y_b = u_b \odot \exp\!\big(s_\psi(u_a, h_t)\big) + t_\psi(u_a, h_t),
\end{aligned}
\label{eq:channel_coupling}
\end{equation}
where $\operatorname{split}_c$ partitions the input vector and $s_\psi,t_\psi$ are conditioned on $h_t$.

The key advantage of invertibility appears during training. Rather than corrupting the target and learning to recover it, we start from the clean target $y$ and run the flow backward to obtain
$u=T_\psi^{-1}(y;h_t)$.
We can therefore evaluate its exact conditional likelihood using change of variables:
\begin{equation}
    \log p_\psi(y\mid h_t)
    =
    \log p_0(T_\psi^{-1}(y;h_t))
    +
    \log
    \left|
    \det
    \frac{\partial T_\psi^{-1}(y;h_t)}{\partial y}
    \right|.
    \label{eq:flow_likelihood}
\end{equation}
The first term encourages the transformed targets to follow the Gaussian base distribution, while the Jacobian term accounts for the corresponding change in volume. With invertibility, this provides a tractable likelihood while preserving a one-to-one mapping between targets and latent codes.

This construction has three useful consequences. First, the model learns directly from clean targets, providing a direct likelihood signal to the autoregressive state without a noisy surrogate objective. Second, it models a full conditional distribution rather than a point estimate: unlike squared-error regression, which favors the conditional mean, the flow can represent multiple plausible outputs. Third, training and generation are simply two directions of the same learned mapping. Training maps clean targets to Gaussian latents; at inference, we reverse the direction, sample $u\sim p_0$, and evaluate $T_\psi(u;h_t)$ once to obtain a continuous prediction without iterative denoising.

\textbf{Unified Likelihood Training.}
\label{sec:training_objective}
\autoflow places discrete and continuous prediction under the same probabilistic objective. For text, we optimize the standard next-token cross-entropy, $-\log p_\theta(x_t\mid h_{t-1})$; for continuous signals, we optimize the negative flow likelihood, $-\log p_\psi(y_t\mid h_{t-1})$. The full objective is:
\begin{equation}
    \mathcal{L}
    =
    \mathcal{L}_{\mathrm{text}}
    +
    \lambda \mathcal{L}_{\mathrm{cont}} .
    \label{eq:full_objective}
\end{equation}
Both modalities therefore train the shared autoregressive backbone by maximizing the likelihood of the next observation, without introducing a separate denoising objective for continuous signals. We hypothesize that this closer training interface makes generation more useful for the shared representation; Table~\ref{tab:mechanistic_new} tests this through gradient variance, context dependence, and generation--understanding gradient alignment.

\textbf{Autoregressive Generation.}
\label{sec:inference}
At inference, \autoflow generates multimodal sequences left to right. Given a prefix $s_{\leq t}$, the transformer produces $h_t$; the next element is sampled either from the categorical language head or, for a continuous target, from the conditional flow.

Because each continuous prediction requires only a single flow evaluation, \autoflow avoids the iterative sampling required by diffusion. This is particularly useful when prediction occurs repeatedly inside a larger computation loop: interleaved multimodal reasoning alternates between generation and perception, while robot policies must produce actions under tight latency constraints.


\begin{figure}[t]
\centering
\includegraphics[width=\linewidth]{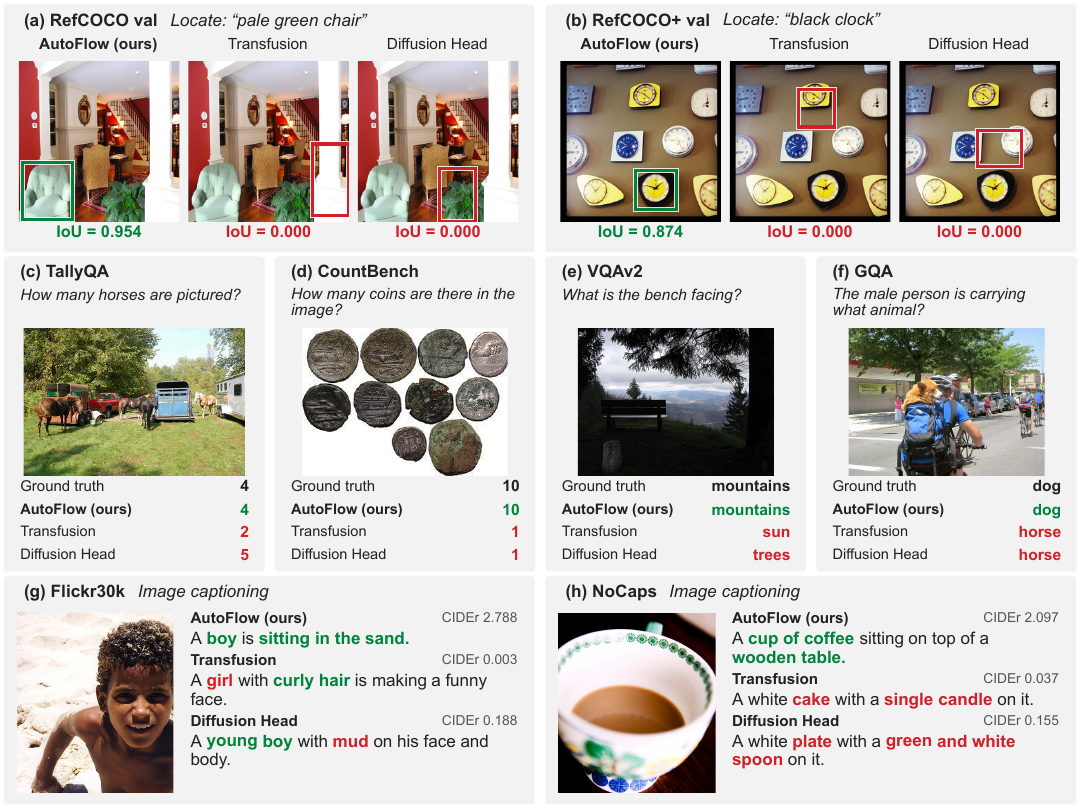}
\caption{Downstream visual understanding after T2I-only pretraining and understanding fine-tuning: (a,b) visual grounding on RefCOCO and RefCOCO+; (c,d) counting on TallyQA and CountBench; (e,f) visual question answering on VQAv2 and GQA; and (g,h) image captioning on Flickr30k and NoCaps. Green/red marks correct/incorrect predictions or highlighted caption details.}
\label{fig:transfer_new}
\end{figure}

\providecommand{\resultpending}{\textit{TBD}}
\providecommand{\revisionfigure}[3]{%
  \IfFileExists{#1}{\includegraphics[width=\linewidth]{#1}}{%
    \fbox{\parbox[c][#2][c]{\dimexpr\linewidth-2\fboxsep-2\fboxrule\relax}{%
      \centering\small\textbf{Visualization placeholder}\\[4pt]#3}}}}

\begin{table}[t]
\centering
\footnotesize
\setlength{\tabcolsep}{2.5pt}
\caption{Generation-to-understanding transfer after T2I-only pretraining and downstream fine-tuning ($\uparrow$). $\dagger$: CIDEr; other task scores are accuracy (\%). RefCOCO and RefCOCO+ report validation Acc@0.5. Bold marks the best scores; Avg. is the unweighted mean of eight task scores.}
\label{tab:transfer_new}
\resizebox{\linewidth}{!}{%
\begin{tabular}{lccccccccc}
\toprule
Method & Flickr$^{\dagger}$ & NoCaps$^{\dagger}$ & RefCOCO & RefCOCO+ & TallyQA & CountBench & VQAv2 & GQA & Avg. \\
\midrule
Transfusion
& 23.9 & 25.5 & 32.4 & 17.8 & 48.3 & 9.8 & 53.2 & 44.7 & 32.0 \\

\textcolor{rebuttalblue}{Flow Head}
& 33.7 & 36.1 & 46.9 & 27.6 & 51.6 & 18.5
& \textbf{56.0} & 46.4 & 39.6 \\

\rowcolor{gray!15}
\color{black} \autoflow (Ours)
& \textbf{34.2} & \textbf{36.9} & \textbf{61.0}
& \textbf{43.8} & \textbf{53.4} & \textbf{19.7}
& \textbf{56.0} & \textbf{47.0} & \textbf{44.0} \\
\bottomrule
\end{tabular}%
}
\end{table}

\section{Experiments}
\label{sec:experiments}
We evaluate generation-to-understanding transfer and interleaved visual reasoning through fine-tuning, then assess pretrained generation and understanding directly. Gradient diagnostics probe the underlying optimization behavior, and robot control tests the approach on continuous action prediction.

\subsection{Experimental Setup}
\label{subsec:exp_setup}
\textbf{Models and pretraining settings.}
We compare \autoflow with a Transfusion-style model~\citep{zhou2025transfusion} and a MAR-inspired \textcolor{rebuttalblue}{Flow Head}~\citep{li2024autoregressive}, all using the same autoregressive LLM backbone. \autoflow and the \textcolor{rebuttalblue}{Flow Head} differ only in their continuous-output heads, whereas Transfusion uses the backbone itself for diffusion denoising. We pretrain on LLaVA-ReCap-CC12M~\citep{liu2024llavanext} and COCO captioning data under two settings: \emph{T2I-only}, which learns text-to-image generation, and \emph{T2I--I2T co-training}, which jointly learns image generation and image-to-text captioning. Figure~\ref{fig:training_protocol} summarizes the checkpoint usage; full hyperparameters are in Appendix~\ref{app:protocol_new}.

\textbf{Generation-to-understanding transfer.}
Following the evaluation-through-fine-tuning paradigm of PaliGemma~2~\citep{steiner2024paligemma}, we initialize understanding fine-tuning from \emph{T2I-only checkpoints}. This isolates generation-to-understanding transfer from direct I2T pretraining supervision and the choice of generation--understanding loss weight $\lambda$. We evaluate eight benchmarks: Flickr and NoCaps~\citep{agrawal2019nocaps} captioning; RefCOCO and RefCOCO+ validation grounding~\citep{yu2016modeling}; TallyQA~\citep{acharya2019tallyqa} and CountBench~\citep{paiss2023teaching} counting; and VQAv2~\citep{goyal2017making} and GQA~\citep{hudson2019gqa} question answering. Captioning uses CIDEr~\citep{vedantam2015cider}; other tasks use accuracy, with IoU $\geq0.5$ for grounding. Fine-tuning budgets and cross-dataset evaluations are specified in Appendix~\ref{app:understanding_hparams}.

\textbf{Interleaved reasoning fine-tuning.}
We initialize from \emph{T2I--I2T co-trained checkpoints}, since interleaved reasoning requires both generating and interpreting images. We fine-tune separately on ThinkMorph~\citep{gu2026thinkmorph} navigation and Jigsaw for 4,000 steps, using 6,000 examples per task and 256-pixel images. Navigation evaluates action sequences on 400 FrozenLake grids ($3\times3$--$6\times6$); Jigsaw evaluates piece-order choices on 400 problems. We report answer accuracy with 1 image-sampling step for \autoflow, 1 or 10 for Transfusion, and 1 or 20 for the \textcolor{rebuttalblue}{Flow Head}. Traces follow the Zebra-CoT serialization format~\citep{li2025zebra}.

\begin{figure}[t]
\centering
\includegraphics[width=0.99\linewidth]{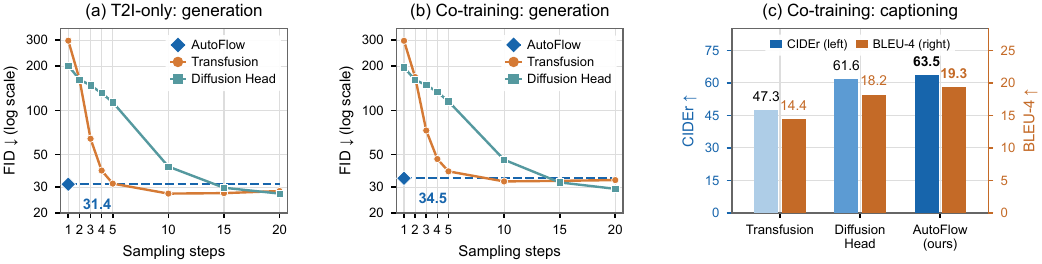}
\caption{Direct evaluation of pretrained generation and understanding, before downstream fine-tuning. (a,b) FID versus sampling steps under T2I-only pretraining and T2I--I2T co-training (log scale). AutoFlow uses one step; dashed lines mark its FID for reference. (c) COCO Karpathy test (5k) captioning after 200k co-training steps: CIDEr (blue, left axis) and BLEU-4 (orange, right axis).}
\label{fig:generation_efficiency_new}
\end{figure}

\textbf{Direct pretrained-model evaluation.}
Before downstream fine-tuning, we evaluate 200K-step checkpoints from \emph{both} pretraining settings with FID~\citep{heusel2017gans}, using 1 base sampling step for \autoflow and 1--20 for the diffusion-based baselines. We additionally evaluate \emph{co-trained checkpoints} on COCO Karpathy test~\citep{karpathy2015deep} using CIDEr and BLEU-4. These measurements assess pretrained generation and captioning directly (Figure~\ref{fig:generation_efficiency_new}), complementing the fine-tuning evaluations above.

\textbf{Optimization diagnostics.}
Using T2I--I2T co-trained checkpoints and matched training batches, we measure intrinsic gradient variance, the generation gradient on the conditioning representation, and generation--understanding gradient cosine to assess optimization stability, conditioning strength, and objective compatibility, respectively.

\textbf{Real-robot control.}
All robot policies use Qwen3-VL-2B-Instruct with the Diffusion Head, the Flow Head~\citep{black2026pi0visionlanguageactionflowmodel,intelligence2025pi05visionlanguageactionmodelopenworld}, or the \autoflow action head. We evaluate a 6-DoF Piper arm~\citep{agilex_piper} with a 1-DoF gripper on cup placement onto a coaster (PC), stacking a blue cube on a wooden cube (SC), and phone placement onto a stand (PP). Policies predict action chunks from the backbone state and robot history. Each method runs 30 rollouts per task; we report success counts, mean success rate, and Wilson 95\% intervals over 90 pooled rollouts. Action-head sampling budgets are 16 for the Diffusion Head, 5 for the Flow Head, and 1 for \autoflow.

\subsection{Transfer from Image Generation to Understanding}
\label{subsec:transfer}

Table~\ref{tab:transfer_new} compares downstream understanding
after T2I-only pretraining and understanding fine-tuning.
\textcolor{rebuttalblue}{\autoflow achieves the highest average
score across eight tasks,} with an average score of 44.0
versus 39.6 for the \textcolor{rebuttalblue}{Flow Head}
and 32.0 for Transfusion.
The largest gains over the \textcolor{rebuttalblue}{Flow Head}
are in grounding: 14.1 points on RefCOCO and 16.2 on
RefCOCO+. Smaller gains in captioning, counting, and GQA
show that the benefit extends across understanding tasks.
Appendix~\ref{app:gmm_baseline} compares \autoflow with a Gaussian mixture model (GMM) head trained under the same protocol.

Figure~\ref{fig:transfer_new} presents qualitative comparisons
of downstream grounding, counting, question answering,
and captioning under the same T2I-only transfer protocol.
In these examples, \autoflow predicts the correct regions
and answers and captures key caption details that the
baselines miss.


\begin{figure}[t]
\centering
\includegraphics[width=\linewidth]{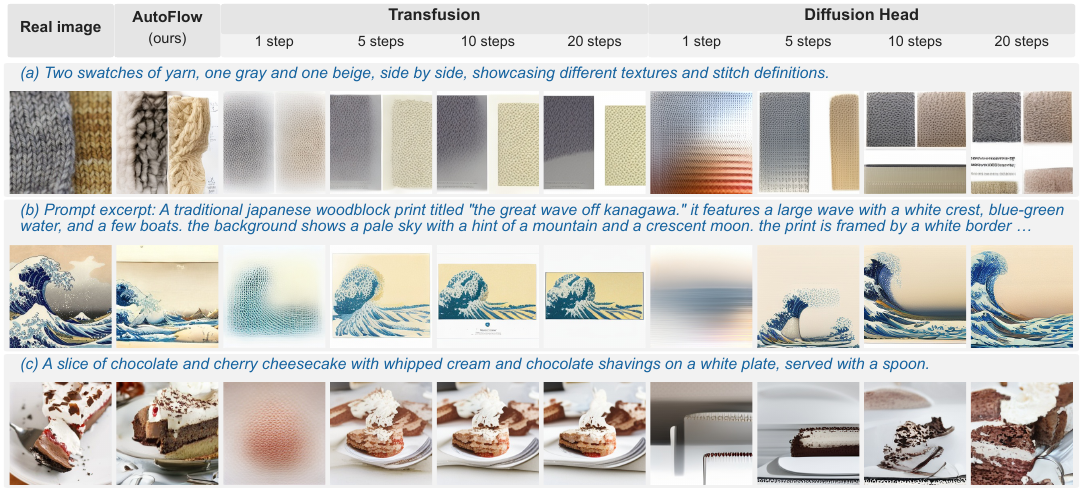}
\caption{Selected image-generation examples from 200K-step T2I-only checkpoints. Each row shares a training-set prompt and random seed; the associated real image is shown on the left. Transfusion and the \textcolor{rebuttalblue}{Flow Head} use 1, 5, 10, and 20 sampling steps.}
\label{fig:generation_samples_new}

\end{figure}

\subsection{Interleaved Visual Chain-of-Thought Reasoning}
\label{subsec:interleaved_new}
Visual chain-of-thought can support multimodal reasoning by generating intermediate visual states that complement textual analysis, as demonstrated by ThinkMorph~\citep{gu2026thinkmorph}. Starting from T2I--I2T co-trained checkpoints, we fine-tune on interleaved traces and compare final-answer accuracy on navigation and Jigsaw across image-sampling budgets (Table~\ref{tab:interleaved_new}).

\begin{table}[h]
\centering
\small
\caption{Interleaved reasoning accuracy after fine-tuning T2I--I2T co-trained checkpoints on spatial navigation and Jigsaw. Steps denotes the sampling steps per generated image; each column uses the same budget on both tasks.}
\label{tab:interleaved_new}
\begin{tabular}{lccccc}
\toprule
Method & \multicolumn{2}{c}{Transfusion} & \multicolumn{2}{c}{\textcolor{rebuttalblue}{Flow Head}} & \autoflow (Ours) \\
\cmidrule(lr){2-3}\cmidrule(lr){4-5}\cmidrule(l){6-6}
Steps $\downarrow$ & 1 & 10 & 1 & 20 & 1 \\
\midrule
Spatial navigation $\uparrow$ & 26.2 & 26.8 & 27.8 & 30.8 & \cellcolor{gray!15}\textbf{38.8} \\
Jigsaw $\uparrow$ & 41.5 & 41.8 & 43.5 & 45.5 & \cellcolor{gray!15}\textbf{46.8} \\
\bottomrule
\end{tabular}
\end{table}

\begin{figure}[t]
\centering
\includegraphics[width=\linewidth]{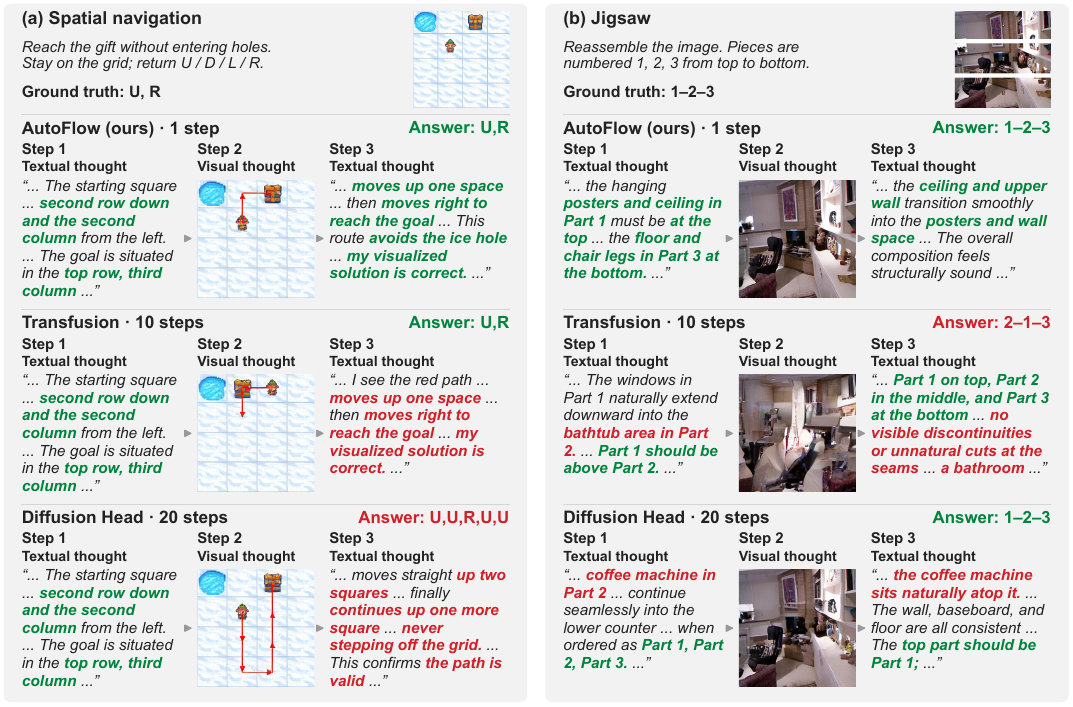}
\caption{Interleaved reasoning on (a) navigation and (b) Jigsaw. Read each row left to right: text $\rightarrow$ generated image $\rightarrow$ text; final answers appear beside method names. Green/red marks correct/incorrect claims or answers. Excerpts are verbatim (ellipses mark omissions); images are unmodified. See Appendix~\ref{app:qualitative_new} for annotation and selection details.}
\label{fig:interleaved_new}
\end{figure}

With one image-sampling step, \autoflow reaches 38.8\% accuracy on navigation and 46.8\% on Jigsaw, exceeding the 20-step \textcolor{rebuttalblue}{Flow Head} (30.8\%/45.5\%) and 10-step Transfusion (26.8\%/41.8\%). It also leads both baselines at an equal one-step budget. The gains are larger on navigation, but both tasks show higher answer accuracy with fewer sampling evaluations when generation and understanding operate within the same reasoning chain.
Appendix~\ref{app:image_withholding} examines how withholding generated images at the final answer stage affects accuracy.
Figure~\ref{fig:interleaved_new} highlights \autoflow's consistency across the displayed reasoning steps, generated images, and correct final answers. The baselines can return correct answers despite intermediate errors: Transfusion gives the correct navigation answer but generates a conflicting path, while the \textcolor{rebuttalblue}{Flow Head} selects the correct Jigsaw order but reasons about a nonexistent coffee machine.

\subsection{Pretrained Generation and Understanding}
\label{subsec:generation_new}
Figure~\ref{fig:generation_efficiency_new} evaluates the 200K-step pretrained checkpoints before downstream fine-tuning. Panels (a,b) compare FID across sampling budgets for T2I-only pretraining and T2I--I2T co-training, respectively. With one base sampling step, \autoflow obtains 31.4 FID after T2I-only pretraining and 34.5 after T2I--I2T co-training, versus 298.1/297.6 for Transfusion and 201.5/196.0 for the \textcolor{rebuttalblue}{Flow Head} at one step. Both baselines improve with additional steps: 10-step Transfusion reaches 27.1/32.8, and the 20-step \textcolor{rebuttalblue}{Flow Head} reaches 27.1/29.2. Thus, \autoflow offers much better single-step quality, while the multi-step baselines attain lower FID. Inference FLOPs and the corresponding FID comparisons are provided in Appendix~\ref{app:generation_flops}.

\textbf{Understanding under co-training.}
At 200k co-training steps, \autoflow achieves 63.5 CIDEr and 19.3 BLEU-4 on COCO Karpathy test, exceeding the \textcolor{rebuttalblue}{Flow Head} (61.6/18.2) and Transfusion (47.3/14.4) in Figure~\ref{fig:generation_efficiency_new}c. Co-training thus combines stronger captioning with one-step base sampling. These direct captioning scores complement the downstream transfer results in Section~\ref{subsec:transfer}.
Figure~\ref{fig:generation_samples_new} visualizes selected image-generation outputs from 200K-step T2I-only checkpoints. Each row shares a prompt and random seed and includes the associated real training image.

\subsection{Mechanistic Evidence for the Transfer Advantage}
\label{subsec:mechanistic}
Using T2I--I2T co-trained checkpoints for all three diagnostics, we test whether the continuous-generation objective provides a stable training signal that engages the autoregressive condition and aligns with understanding. Diffusion's noise-dependent reconstruction task motivates this hypothesis (Section~\ref{sec:diffusion_bottleneck}); Table~\ref{tab:mechanistic_new} reports the matched-batch diagnostics.

\begin{table}[t]
\centering
\small
\caption{Matched-batch optimization diagnostics on T2I--I2T co-trained checkpoints: gradient variance, conditioning-signal magnitude, and generation--understanding alignment. $\downarrow$ indicates lower is better. $\uparrow$ indicates higher is better.}
\label{tab:mechanistic_new}
\begin{tabular}{lccc}
\toprule
Measurement & \autoflow (Ours) & \textcolor{rebuttalblue}{Flow Head} & Transfusion \\
\midrule
Intrinsic gradient variance $\downarrow$ & \textbf{0.0039} & 0.0366 & 1.1444 \\
Generation gradient on conditioning $\uparrow$ & $\mathbf{4.58\!\times\!10^{-4}}$ & $2.27\!\times\!10^{-5}$ & --- \\
Generation--understanding gradient cosine $\uparrow$ & \textbf{0.276} & 0.132 & 0.104 \\
\bottomrule
\end{tabular}
\end{table}

\textbf{Optimization stability and conditioning.}
\autoflow's intrinsic gradient variance is 0.0039, approximately $293\times$ lower than Transfusion's and $9.4\times$ lower than the \textcolor{rebuttalblue}{Flow Head}'s. Its generation gradient on the conditioning representation is approximately $20\times$ larger than the \textcolor{rebuttalblue}{Flow Head}'s. Timestep-wise measurements further show that the \textcolor{rebuttalblue}{Flow Head} has weaker conditioning gradients near both the clean and noisy ends of its diffusion trajectory (Appendix~\ref{app:conditioning_timesteps}).

\textbf{Generation--understanding alignment.}
\autoflow achieves the highest gradient cosine, 0.276 versus 0.132 for the \textcolor{rebuttalblue}{Flow Head} and 0.104 for Transfusion. All are positive, with \autoflow showing the strongest alignment. Together, these diagnostics support the hypothesis that exact-likelihood generation provides training signals more compatible with understanding, consistent with the transfer and interleaved-reasoning results.

\subsection{Vision-Language-Action Policy Learning}
\label{subsec:vla_new}

\begin{table}[t]
\centering
\small
\caption{Real-robot success over 30 rollouts per task. All methods use Qwen3-VL-2B-Instruct as the transformer backbone. We evaluate three tasks: cup placement (PC);  cube stacking (SC); and place phone on the charger (PP). Average success equals number of pooled successes divided by 90. Wilson intervals use that pooled count, where we report the 95\% confidence interval.}
\label{tab:vla_rollout_new}
\begin{tabular}{lccccccc}
\toprule
Head & Params & Steps $\downarrow$ & PC & SC & PP & Avg. (\%) $\uparrow$ & Wilson 95\% CI \\
\midrule
Diffusion Head & 73.9M & 16 & 17/30 & 11/30 & 5/30 & 36.7 & [27.4, 47.0] \\
Flow Head & 73.8M & 5 & 16/30 & 13/30 & 7/30 & 40.0 & [30.5, 50.3] \\
\rowcolor{gray!15}
\autoflow (Ours) & \textbf{52.5M} & \textbf{1} & \textbf{26/30} & \textbf{23/30} & \textbf{11/30} & \textbf{66.7} & \textbf{[56.4, 75.5]} \\
\bottomrule
\end{tabular}
\end{table}

\begin{figure}[!htbp]
\centering
\includegraphics[width=\linewidth]{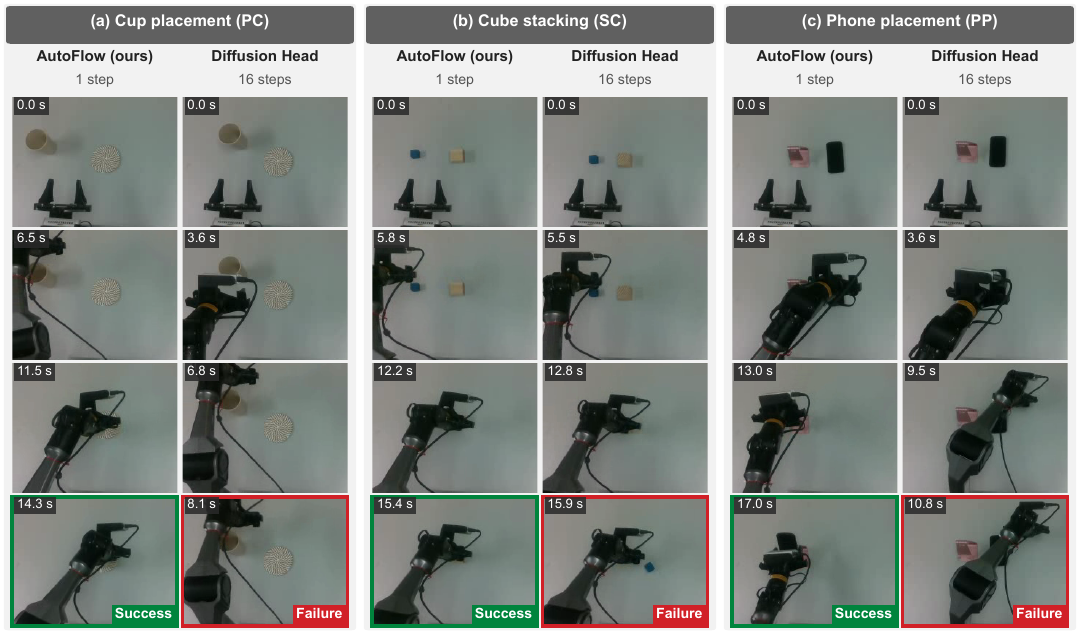}
\caption{Selected robot rollouts for (a) cup placement, (b) cube stacking, and (c) phone placement. Each method column shows four state-based keyframes from top to bottom in a fixed overhead view; AutoFlow ends at the first visually verified successful release. Green/red borders mark successful/failed rollouts. AutoFlow uses one action-head sampling step and the Diffusion Head uses 16. AutoFlow outperforms diffusion with lower action latency and higher success rate on real robots.}
\label{fig:vla_rollouts_new}
\end{figure}

Table~\ref{tab:vla_rollout_new} evaluates the same continuous-prediction interface on three robot tasks, using the protocol in Section~\ref{subsec:exp_setup}.
\autoflow succeeds in 60 of 90 rollouts and leads on every task. Its 66.7\% average exceeds the Diffusion Head by 30.0 points and the Flow Head by 26.7 points, while its 52.5M-parameter head is approximately 29\% smaller and uses one sampling step rather than 16 or 5. This combines higher control success with a smaller head and fewer sampling evaluations. Figure~\ref{fig:vla_rollouts_new} shows selected successful \autoflow executions alongside failed Diffusion Head rollouts.

\section{Conclusion}
We introduced \autoflow, a framework for extending next-token prediction to continuous signals through conditional normalizing flows. Our main result is that directly modeling the likelihood of the next continuous vector better connects generation and understanding: training for image generation produces representations that transfer more effectively to visual understanding than diffusion-based alternatives. The same interface supports efficient single-pass generation, interleaved visual reasoning, and real-time robot control. These results suggest that next-vector prediction can extend the simplicity and generality of next-token prediction beyond language.

\section*{Acknowledgements}
This research was supported in part by a gift from Amazon, NSF grant CCF-2309866, and an NVIDIA Academic Award. We also acknowledge computational resources provided by the Advanced Cyberinfrastructure Coordination Ecosystem: Services \& Support (ACCESS) program, supported by the U.S. National Science Foundation under grants \#2138259, \#2138286, \#2138307, \#2137603, and \#2138296.

\clearpage
\bibliography{ref,ref_new}
\bibliographystyle{iclr2027_conference}
\clearpage
\subsection*{AI use statement}
Generative AI tools were used to polish the writing of this paper, assist in checking the correctness of experimental implementations, and help search for relevant literature. They were not used to develop the research ideas or methods, or draw conclusions from the results.


\appendix
\raggedbottom

\section{Experimental Protocol and Implementation Details}
\label{app:protocol_new}

\begin{figure}[!htbp]
\centering
\includegraphics[width=\linewidth]{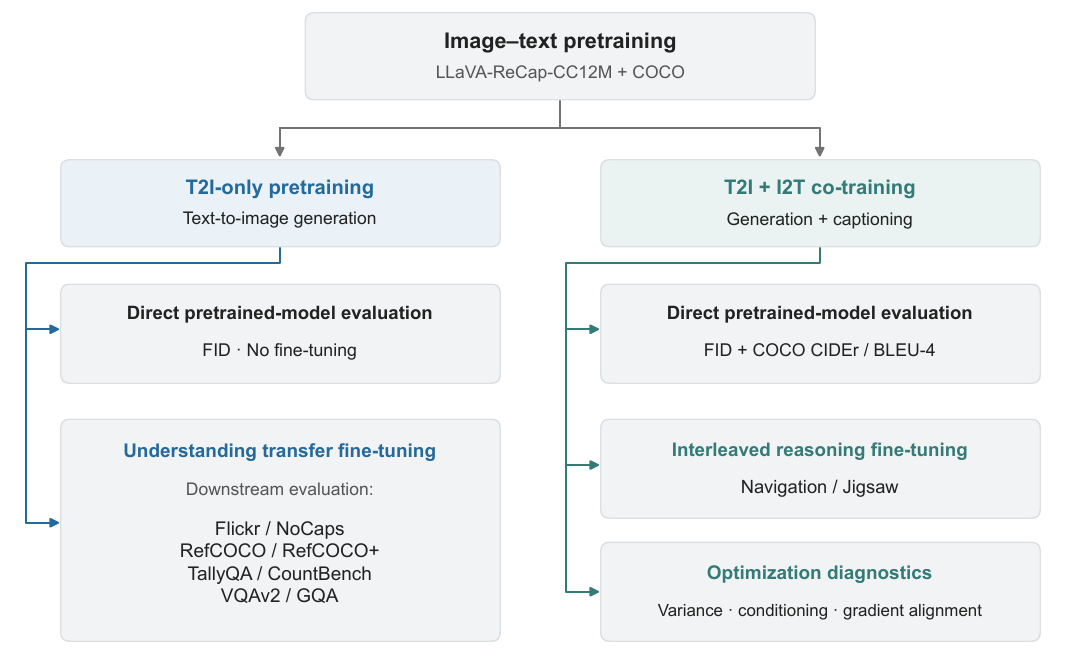}
\caption{Image--text pretraining and evaluation protocols. T2I-only checkpoints initialize understanding transfer (Table~\ref{tab:transfer_new}; Figure~\ref{fig:transfer_new}); T2I--I2T co-trained checkpoints initialize interleaved reasoning (Table~\ref{tab:interleaved_new}). Direct evaluation uses pretrained checkpoints without fine-tuning (Figure~\ref{fig:generation_efficiency_new}). All three optimization diagnostics use co-trained checkpoints. Evaluation and fine-tuning are separate uses of each checkpoint.}
\label{fig:training_protocol}
\end{figure}

\paragraph{Training settings and evaluation scope.}
We use two image--text pretraining settings on LLaVA-ReCap-CC12M~\citep{liu2024llavanext} and COCO captioning data: T2I-only and T2I--I2T co-training. Figure~\ref{fig:training_protocol} summarizes their downstream uses. Understanding transfer starts from T2I-only checkpoints (Table~\ref{tab:transfer_new} and Figure~\ref{fig:transfer_new}), excluding direct I2T supervision during image--text pretraining. Interleaved reasoning starts from co-trained checkpoints, which support both image generation and interpretation. Separately, direct evaluation at 200K pretraining steps measures FID for both settings and COCO Karpathy test (5K) CIDEr/BLEU-4 for co-training, before any downstream fine-tuning (Figure~\ref{fig:generation_efficiency_new}). All three gradient diagnostics use T2I--I2T co-trained checkpoints. Robot policies use the separate training protocol in Appendix~\ref{app:vla_hparams}.

\subsection{Image Pretraining}
\label{app:pretraining_hparams}

Table~\ref{tab:pretraining_hparams} summarizes T2I-only pretraining and T2I--I2T co-training. The training corpus combines LLaVA-ReCap-CC12M with COCO captioning data. Long and short captions are sampled with equal probability.

\par\medskip\noindent\begin{minipage}{\linewidth}
\centering
\small
\captionof{table}{Image-pretraining configuration. Counts refer to image--text training samples.}
\label{tab:pretraining_hparams}
\begin{tabular}{@{}>{\raggedright\arraybackslash}p{0.29\linewidth}>{\raggedright\arraybackslash}p{0.67\linewidth}@{}}
\toprule
Hyperparameter & Value \\
\midrule
Backbone & Qwen2.5-1.5B-Instruct \\
Attention and positions & FlashAttention-2 for the autoregressive backbone; 1D RoPE. Transfusion uses SDPA with bidirectional attention within image-token blocks. \\
Image representation & 256-pixel images; KL-16 VAE (\texttt{kl16.ckpt}); $16\times16$ latent grid with 16 channels (256 visual tokens); latent scale 0.201779 \\
Training corpus & LLaVA-ReCap-CC12M: 9.79M samples; COCO: 567K samples; approximately 10.35M combined \\
Caption sampling & Long/short captions: 50\%/50\%; caption dropout: 0.1; maximum length: 256 tokens \\
Effective batch size & $28$ images/GPU $\times\ 8$ GPUs $=224$; gradient accumulation: 1 \\
Training budget & 200K steps (44.8M sample presentations, approximately 4.3 epochs) \\
Co-training task mixture & Text-to-image / image-to-text: 0.8 / 0.2 \\
Optimizer & AdamW; $\beta=(0.9,0.95)$; $\epsilon=10^{-8}$ \\
Weight decay / gradient clip & 0.1 / 3.0 \\
EMA decay & 0.9999 \\
Warmup phase & First 5,000 steps: head/projector LR rises from 0 to $5\times10^{-4}$, then decays with a cosine schedule to $1.2\times10^{-5}$ \\
Subsequent LR schedule & Cosine decay from $1.2\times10^{-5}$ to $2.5\times10^{-6}$ through step 200K \\
\bottomrule
\end{tabular}
\end{minipage}\par\medskip

\paragraph{Image-Head Architectures and Loss Weights.}
{\color{rebuttalblue}
AutoFlow and the Flow Head use approximately matched
171M-parameter image heads, while Transfusion performs
rectified-flow velocity prediction directly through the
backbone without a separate image-generation head.

For T2I--I2T co-training, the objective is
$\mathcal{L} = \mathcal{L}_{\mathrm{T2I}}
+ \lambda_{\mathrm{und}} \mathcal{L}_{\mathrm{I2T}}$.
Table~\ref{tab:image_head_config} summarizes the
method-specific configurations.
}

\begin{table}[th]
\centering
\color{rebuttalblue}
\caption{Image-head architectures, parameter counts,
and I2T loss weights for co-training.}
\label{tab:image_head_config}
\small
\setlength{\tabcolsep}{3pt}
\begin{tabular}{lp{5.0cm}cc}
\toprule
Method & Image-head architecture
& Params & $\lambda_{\mathrm{und}}$ \\
\midrule
AutoFlow
& 12 affine-coupling layers, width 1024,
two residual blocks per layer, AdaLN conditioning,
alternating masks, and fixed orthogonal mixing
& 170.9M & 0.1 \\

Flow Head
& 12 AdaLN residual MLP blocks,
width 1632, MLP ratio 1.0
& 170.7M & 0.01 \\

Transfusion
& Backbone-based rectified flow;
no separate generation head
& -- & 0.1 \\
\bottomrule
\end{tabular}
\end{table}

{\color{rebuttalblue}
The Flow Head produces substantially smaller generation
gradients at the conditioning interface (approximately
20$\times$ lower than AutoFlow). We therefore use a smaller
I2T coefficient for the Flow Head to increase the relative
contribution of generation during co-training.
}

\paragraph{FID Evaluation Protocol.}
{\color{rebuttalblue}
We evaluate image generation using 5,000 image--caption
pairs from the COCO Karpathy test split. For each pair,
we generate one $256\times256$ image conditioned on
the first reference caption.

The reference distribution consists of the corresponding
5,000 real images, bicubically resized to
$256\times256$ without cropping. FID is computed using
InceptionV3 features from \texttt{pytorch-fid}.
We use EMA checkpoints with decay 0.9999 and fixed
random seeds per rank.

For classifier-free guidance (CFG), we evaluate guidance
scales from 1.0 to 5.0 in increments of 0.5 and report
the lowest FID achieved by each method.
}

\subsection{Understanding Fine-Tuning}
\label{app:understanding_hparams}

All compared methods use the common optimization settings in Table~\ref{tab:understanding_hparams}, initialized from the EMA weights of their 200K-step T2I-only pretraining checkpoints. Table~\ref{tab:understanding_budgets} specifies the task-specific training budgets and cross-dataset evaluations. NoCaps, RefCOCO+, and CountBench receive no additional task-specific fine-tuning.

\par\medskip\noindent\begin{minipage}{\linewidth}
\centering
\small
\captionof{table}{Shared hyperparameters for downstream understanding fine-tuning.}
\label{tab:understanding_hparams}
\begin{tabular}{@{}>{\raggedright\arraybackslash}p{0.29\linewidth}>{\raggedright\arraybackslash}p{0.67\linewidth}@{}}
\toprule
Hyperparameter & Value \\
\midrule
Initialization & EMA weights from the 200K-step T2I-only pretraining checkpoint \\
Trainable components & Full model except the VAE \\
Optimizer & AdamW; $\beta=(0.9,0.95)$; weight decay: 0 \\
Learning rate & $2\times10^{-5}$; 200-step warmup; cosine decay to $2\times10^{-6}$ \\
Effective batch size & $28$ samples/GPU $\times\ 8$ GPUs $=224$ \\
Maximum text length & 96 tokens \\
Gradient clip & 1.0 \\
Precision / seed & Bfloat16 autocast / 0 \\
\bottomrule
\end{tabular}
\end{minipage}\par\medskip

\par\medskip\noindent\begin{minipage}{\linewidth}
\centering
\small
\captionof{table}{Fine-tuning budgets and evaluation datasets. Cross-dataset evaluations use the indicated fine-tuned checkpoint without further adaptation.}
\label{tab:understanding_budgets}
\begin{tabular}{@{}lrl@{}}
\toprule
Fine-tuning dataset & Steps & Evaluation \\
\midrule
Flickr30k captioning & 2,000 & Flickr30k \\
COCO captioning & 2,000 & NoCaps (cross-dataset) \\
RefCOCO & 2,000 & RefCOCO; RefCOCO+ (cross-dataset) \\
TallyQA & 4,000 & TallyQA; CountBench (cross-dataset) \\
VQAv2 & 6,000 & VQAv2 \\
GQA & 6,000 & GQA \\
\bottomrule
\end{tabular}
\end{minipage}\par\medskip

\subsection{Interleaved Reasoning Fine-Tuning}
\label{app:interleaved_hparams}

Navigation and Jigsaw initialize from the 200K-step T2I--I2T co-trained checkpoints and each use 4,000 fine-tuning steps with the settings in Table~\ref{tab:interleaved_hparams}.

\par\medskip\noindent\begin{minipage}{\linewidth}
\centering
\small
\captionof{table}{Shared training hyperparameters for interleaved navigation and Jigsaw reasoning.}
\label{tab:interleaved_hparams}
\begin{tabular}{@{}>{\raggedright\arraybackslash}p{0.29\linewidth}>{\raggedright\arraybackslash}p{0.67\linewidth}@{}}
\toprule
Hyperparameter & Value \\
\midrule
Initialization & 200K-step T2I--I2T co-trained checkpoint \\
Optimizer & AdamW; $\beta=(0.9,0.95)$; weight decay: 0 \\
Learning rate & $2\times10^{-5}$; 200-step warmup; cosine decay to $2\times10^{-6}$ \\
Effective batch size & 128; 4 samples/GPU, using 8 GPUs with accumulation 4 or 4 GPUs with accumulation 8 \\
Training steps & 4,000 per task \\
Gradient clip & 1.0 \\
Precision / seed & Bfloat16 / 0 \\
\bottomrule
\end{tabular}
\end{minipage}\par\medskip

\subsection{Gradient Diagnostic Measurement Protocol}
\label{app:gradient_diagnostics}

{\color{rebuttalblue}
We provide additional details on the gradient diagnostics
reported in Table~\ref{tab:mechanistic_new}, including intrinsic gradient variance,
conditioning-gradient magnitude, and generation--understanding
gradient alignment.
All measurements use the 100K-step T2I--I2T co-trained
checkpoints and COCO Karpathy training pairs.

\paragraph{Intrinsic Gradient Variance.}
We measure the stochastic variation induced by each
generation objective while holding the training batch fixed.
For each batch of 32 image--caption pairs, we compute
$K=32$ generation gradients with independently resampled
objective stochasticity. Let $g_k$ denote the $k$-th gradient
and $\bar{g}_b$ their mean. We compute

\begin{equation}
\bar{g}_b = \frac{1}{K}\sum_{k=1}^{K} g_k,
\qquad
V_b =
\frac{
\frac{1}{K}\sum_{k=1}^{K}
\|g_k-\bar{g}_b\|_2^2
}{
\|\bar{g}_b\|_2^2
}.
\end{equation}

We repeat this procedure across eight batches and report
the mean relative variance. Gradients are collected from
all layers of the shared Qwen backbone, excluding the
image-generation head, projectors, and language-model head.
A fixed coordinate subsampling stride of 386 yields
approximately 4M gradient coordinates.

Unlike unnormalized gradient variance, this relative
variance is invariant to uniform loss rescaling: multiplying
the loss by a constant scales both the numerator and
denominator by the same squared factor.

\paragraph{Conditioning-Gradient Magnitude.}
We measure the generation gradient on the image-output
conditioning representation as

\begin{equation}
G_{\mathrm{cond}} =
\frac{
\left\|
\frac{\partial \mathcal{L}_{\mathrm{gen}}}
{\partial Z}
\right\|_F
}{
\sqrt{N_{\mathrm{tokens}}}
},
\end{equation}

where $Z$ denotes the image-output projector's output
derived from the final backbone layer's image-token
hidden states. We evaluate 32 batches of 32
image--caption pairs.

Since gradient magnitude depends on the loss scale,
we interpret this measurement as a descriptive
diagnostic of the training configuration rather than
independent evidence of more useful supervision.

\paragraph{Generation--Understanding Gradient Alignment.}
We measure gradient alignment on the same 64 batches,
each containing 32 COCO Karpathy training pairs.
For each batch, we perform separate backward passes
for the generation and understanding objectives,
both with unit loss weight.

We retain gradients from the shared Qwen backbone,
excluding heads and projectors, and apply the same
fixed coordinate subsampling stride of 386.

Let $\bar{g}_{\mathrm{gen}}$ and
$\bar{g}_{\mathrm{und}}$ denote the generation
and understanding gradients averaged across batches.
We compute their cosine similarity as

\begin{equation}
c =
\frac{
\langle
\bar{g}_{\mathrm{gen}},
\bar{g}_{\mathrm{und}}
\rangle
}{
\|\bar{g}_{\mathrm{gen}}\|_2
\|\bar{g}_{\mathrm{und}}\|_2
}.
\end{equation}

This metric is invariant to positive uniform loss
rescaling and measures the local alignment between
generation and understanding objectives.

\paragraph{Loss Normalization.}
For AutoFlow, the normalizing-flow negative
log-likelihood is summed over 16 latent dimensions
and averaged over image tokens.
For the Flow Head and Transfusion, rectified-flow
velocity MSE is averaged over latent dimensions
and image tokens. The Flow Head additionally
averages over four independent noise/timestep
samples per token.

For understanding, captioning cross-entropy is
averaged over valid text tokens. Each objective
is measured separately with unit loss weight,
without applying the co-training loss coefficients.
}

\subsection{Additional Gradient Variance Analysis on T2I-Only Checkpoints}
\label{app:t2i_gradient_variance}

{\color{rebuttalblue}
To further examine whether the gradient variance advantage
holds under the T2I-only pretraining setting used for
generation-to-understanding transfer, we additionally
measure intrinsic relative gradient variance on
T2I-only checkpoints.

We follow the same measurement protocol described in
Appendix~\ref{app:gradient_diagnostics}.
The relative variance is invariant to uniform loss
rescaling, since both the numerator and denominator
scale by the same squared factor.

As shown in Table~\ref{tab:t2i_gradient_variance},
AutoFlow achieves substantially lower relative gradient
variance than both the Flow Head and Transfusion,
consistent with the trend observed on co-trained
checkpoints.
}

\begin{table}[t]
\centering
\color{rebuttalblue}
\caption{Intrinsic relative gradient variance on
T2I-only checkpoints. Lower is better.
Values are reported as mean $\pm$ standard deviation.}
\label{tab:t2i_gradient_variance}
\small
\setlength{\tabcolsep}{8pt}
\begin{tabular}{lc}
\toprule
Method & Relative variance $\downarrow$ \\
\midrule
Transfusion & $2.86 \pm 0.47$ \\
Flow Head & $0.0236 \pm 0.0117$ \\
AutoFlow (Ours) & $\mathbf{0.0027 \pm 0.0024}$ \\
\bottomrule
\end{tabular}
\end{table}

{\color{rebuttalblue}
These results indicate that AutoFlow's lower
objective-induced gradient variability is not limited
to the T2I--I2T co-training setting.
The generation--understanding gradient cosine is
measured separately on co-trained checkpoints,
where both objectives are jointly optimized.
}

\subsection{Gradient Cosine as a First-Order Optimization Diagnostic}
\label{app:gradient_cosine_analysis}

{\color{rebuttalblue}
Gradient cosine provides a direct first-order measure of
the local compatibility between generation and understanding
objectives.

Let $g_{\mathrm{gen}}$ and $g_{\mathrm{und}}$ denote
the gradients of the generation and understanding losses
with respect to the shared backbone parameters, and let
$c$ denote their cosine similarity.

For a gradient-descent step along the generation gradient,
a first-order Taylor expansion gives
\begin{equation}
\begin{aligned}
&\mathcal{L}_{\mathrm{und}}
(\theta-\eta g_{\mathrm{gen}})
-\mathcal{L}_{\mathrm{und}}(\theta) \\
&\quad =
-\eta \|g_{\mathrm{gen}}\|_2
\|g_{\mathrm{und}}\|_2 c
+ O(\eta^2).
\end{aligned}
\end{equation}

Thus, a positive cosine indicates that a sufficiently small
gradient-descent step along the generation gradient locally
decreases the understanding loss, while a negative cosine
indicates conflicting gradient directions.

As reported in Table~\ref{tab:mechanistic_new}, AutoFlow achieves a higher
generation--understanding gradient cosine
($0.276$) than the Flow Head ($0.132$)
and Transfusion ($0.104$).

This provides a direct first-order measure of objective
compatibility, although it does not by itself establish
causality for downstream transfer.
}

\par\noindent\begin{minipage}{\linewidth}

\subsection{VLA Policy Learning}
\label{app:vla_hparams}

Table~\ref{tab:vla_hparams_new} gives the robot-policy architecture and training settings. The three methods share the same backbone, observation history, action horizon, and optimization configuration; their action heads differ. Sampling steps match the operating points reported in the main experiments.

\par\medskip\noindent\begin{minipage}{\linewidth}
\centering
\small
\captionof{table}{Hyperparameters for VLA policy learning. Head parameters are additional to the shared Qwen3-VL-2B-Instruct backbone.}
\label{tab:vla_hparams_new}
\begin{tabular}{@{}lccc@{}}
\toprule
Hyperparameter & Diffusion Head & Flow Head & \autoflow \\
\midrule
\multicolumn{4}{l}{\textit{Architecture}} \\
Backbone & \multicolumn{3}{c}{Qwen3-VL-2B-Instruct} \\
Vision tower & \multicolumn{3}{c}{Frozen} \\
State projection & \multicolumn{3}{c}{Linear ($7\to2048$)} \\
Head type & MLP & MLP & Affine coupling \\
Head depth / width & \multicolumn{3}{c}{8 / 1280} \\
Head parameters & 73.9M & 73.8M & 52.5M \\
\midrule
\multicolumn{4}{l}{\textit{Data}} \\
Observation history & \multicolumn{3}{c}{2} \\
Action horizon / dimension & \multicolumn{3}{c}{16 / 7} \\
Action normalization & \multicolumn{3}{c}{$[-1,1]$} \\
Training / validation split & \multicolumn{3}{c}{95\% / 5\%} \\
\midrule
\multicolumn{4}{l}{\textit{Training}} \\
Optimizer & \multicolumn{3}{c}{AdamW} \\
Learning rate & \multicolumn{3}{c}{$8\times10^{-5}$} \\
$(\beta_1,\beta_2)$ & \multicolumn{3}{c}{$(0.9,0.999)$} \\
Weight decay & \multicolumn{3}{c}{$10^{-2}$} \\
Batch size & \multicolumn{3}{c}{64} \\
LR warmup & \multicolumn{3}{c}{Linear, 500 steps} \\
Gradient clip & \multicolumn{3}{c}{3.0} \\
Training epochs & \multicolumn{3}{c}{200} \\
EMA & \multicolumn{3}{c}{Not used} \\
\midrule
\multicolumn{4}{l}{\textit{Diffusion and sampling}} \\
Noise schedule & Cosine & --- & --- \\
Training diffusion timesteps & 100 & --- & --- \\
Inference sampling steps & 16 & 5 & 1 \\
\bottomrule
\end{tabular}
\end{minipage}\par\medskip

\end{minipage}\par

\subsection{Robot Demonstrations and Sampling-Budget Selection}
\label{app:robot_budget_selection}

{\color{rebuttalblue}
\paragraph{Robot Demonstrations.}
We collected 100 expert demonstrations per task,
for a total of 300 demonstrations across three
real-robot manipulation tasks: cup placement (PC),
cube stacking (SC), and phone placement (PP).
We use a 95\%/5\% training/validation split.

All methods share the same Qwen3-VL-2B-Instruct
backbone, observation history, action horizon,
head depth/width settings, and optimization
configuration, while differing in their
action-head architectures, as detailed in
Table~\ref{tab:vla_hparams_new}.

\paragraph{Sampling-Budget Selection.}
We select the baseline sampling budgets using
the preliminary sweep shown in Fig.~10.
For each sampling budget, we evaluate
10 rollouts per task and compute the mean
success rate across the three tasks.

For each baseline, we select the sampling
budget achieving the highest average success
rate: 16 steps for the Diffusion Head and
5 steps for the Flow Head. AutoFlow uses
a single sampling step by design.

These operating points are then used consistently
across all three tasks in the subsequent
30-rollout-per-task evaluation reported in Table~\ref{tab:vla_rollout_new}.
This protocol allows each baseline to use its
best-performing sampling budget identified
in the preliminary sweep.
}

\section{Qualitative Analysis for Interleaved Reasoning}
\label{app:qualitative_new}
Figure~\ref{fig:interleaved_new} uses navigation test index 135 ($4\times4$) and Jigsaw test index 257 (three pieces). Examples were selected for clear AutoFlow visual predictions, correct final answers with consistent task-level reasoning, and recognizable baseline images. This is a purposive qualitative comparison, not a random sample. Both displayed AutoFlow outputs use the same variant, with exact variant and checkpoint metadata retained in the source records. Source images are reproduced without retouching. Text excerpts are verbatim spans from before and after the generated-image marker; ellipses mark omitted text. Green/red highlights annotate individual claims against the task input and reference, including correct claims made by baselines; claims about a generated image are also checked against that image. Unhighlighted text is not assigned a correctness label. In the navigation example, Transfusion moves the player from $(2,2)$ to $(1,3)$ and the goal from $(1,3)$ to $(1,2)$ (one-based row, column), with arrows inconsistent with its stated up-then-right path. Its Step 3 assertion that the visualized solution is correct is therefore highlighted in red, while its final answer remains green because it solves the original grid. Complete responses and phrase-level annotations are retained with the figure assets. In Jigsaw, the Diffusion Head returns the correct piece order but bases its explanation on a nonexistent coffee machine, while Transfusion describes bathroom fixtures absent from the input. In contrast, \autoflow's displayed reasoning correctly uses the ceiling and posters above and the floor and chair legs below to support its coherent reconstruction and correct piece order. The displayed ground-truth navigation path is independently verified on the input grid.

\section{Inference FLOPs and Image-Generation Quality}
\label{app:generation_flops}

\begin{figure}[htbp]
\centering
\includegraphics[width=\linewidth]{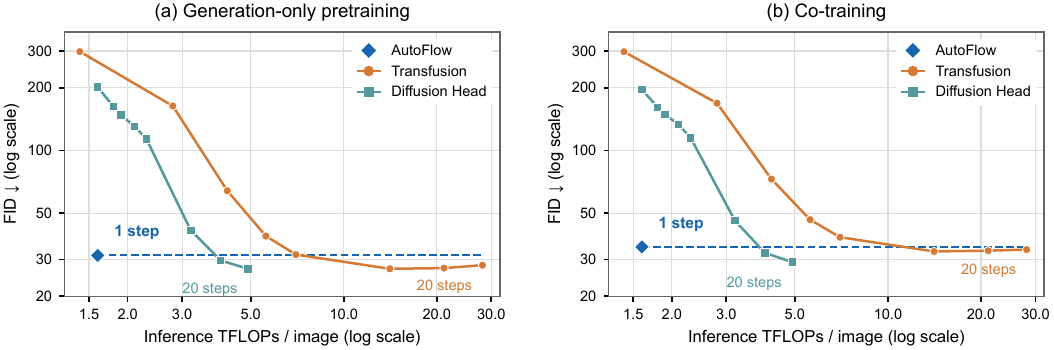}
\caption{FID versus inference TFLOPs per image for (a) generation-only pretraining and (b) co-training. Both axes use logarithmic scales. Baseline markers correspond to 1, 2, 3, 4, 5, 10, 15, and 20 sampling steps. \autoflow has one operating point; its dashed line marks the same FID for reference.}
\label{fig:generation_flops_new}
\end{figure}

Figure~\ref{fig:generation_flops_new} replots the FID sweeps from Figure~\ref{fig:generation_efficiency_new}(a,b) against inference FLOPs per image, using the same step-to-compute mapping for generation-only pretraining and co-training. \autoflow uses 1.6 TFLOPs for its single forward pass. Across the reported sampling budgets, Transfusion increases from 1.4 to 28.1 TFLOPs, while the Diffusion Head increases from 1.6 to 4.9 TFLOPs. The reported configuration uses a 170M-parameter generation head. FLOPs include the backbone, generation head, and additional sampling computation, excluding VAE decoding. The curves show the generation-quality trade-off with computation beyond sampling-step counts.

\section{Gaussian-Mixture Likelihood Baseline}
\label{app:gmm_baseline}

{\color{rebuttalblue}
To disentangle the benefits of clean-target likelihood training
from those of the invertible flow architecture, we additionally
evaluate a Gaussian-mixture model (GMM) prediction head.
The GMM head is trained using the same backbone, data,
training budget, and T2I-only pretraining followed by
understanding fine-tuning protocol as AutoFlow.

As shown in Table~\ref{tab:gmm_transfer}, the GMM head
achieves an average transfer score of 42.3, compared with
39.6 for the Flow Head and 32.0 for Transfusion.
This suggests that clean-target likelihood training contributes
to improved understanding transfer beyond the specific
coupling-flow architecture.
}

\begin{table*}[t]
\centering
\color{rebuttalblue}
\caption{Generation-to-understanding transfer with an
additional GMM likelihood baseline. All methods share
the same backbone, training data, and training budget.
Flickr and NoCaps report CIDEr; other tasks report
accuracy (\%). Avg. is the unweighted mean of eight scores.}
\label{tab:gmm_transfer}

\resizebox{\textwidth}{!}{%
\begin{tabular}{lccccccccc}
\toprule
Method & Flickr & NoCaps & RefCOCO & RefCOCO+
& TallyQA & CountBench & VQAv2 & GQA & Avg. \\
\midrule
Transfusion
& 23.9 & 25.5 & 32.4 & 17.8
& 48.3 & 9.8 & 53.2 & 44.7 & 32.0 \\

Flow Head
& 33.7 & 36.1 & 46.9 & 27.6
& 51.6 & 18.5 & \textbf{56.0} & 46.4 & 39.6 \\

GMM Head
& 33.4 & \textbf{37.0} & 55.8 & 36.6
& 52.4 & \textbf{20.4} & 55.6 & 46.9 & 42.3 \\

AutoFlow (Ours)
& \textbf{34.2} & 36.9
& \textbf{61.0} & \textbf{43.8}
& \textbf{53.4} & 19.7 & \textbf{56.0}
& \textbf{47.0} & \textbf{44.0} \\
\bottomrule
\end{tabular}%
}
\end{table*}

{\color{rebuttalblue}
The GMM head recovers a substantial portion of the transfer
gain, particularly in visual grounding. Compared with the
Flow Head, it improves RefCOCO and RefCOCO+ by 8.9 and
9.0 points, respectively.

Despite its strong transfer performance, the GMM head
achieves lower image-generation quality than AutoFlow
(FID 38.0 versus 31.4). The GMM represents the output
as a finite mixture of diagonal Gaussians, whereas
AutoFlow transforms a Gaussian base distribution through
learned nonlinear invertible mappings. Its conditional
output density is therefore not restricted to a finite
Gaussian-mixture form.

Overall, AutoFlow achieves a better joint trade-off,
with higher average understanding transfer performance
(44.0 versus 42.3) and lower FID (31.4 versus 38.0).
These results support the contribution of clean-target
likelihood training while suggesting an additional
benefit from the flexible invertible density
parameterization.
}

\section{Additional Ablation Studies}

\subsection{Image Withholding Ablation}
\label{app:image_withholding}

{\color{rebuttalblue}
To assess the contribution of generated visual intermediates,
we withhold generated images from the final answer stage.
As shown in Table~\ref{tab:image_withholding},
\autoflow achieves the highest full-interleaved accuracy
on both navigation and Jigsaw. Withholding images reduces
its accuracy by 14.3 and 14.0 points, respectively,
larger than the drops observed for the baselines.
These results indicate that generated visual intermediates
contribute substantially to \autoflow's interleaved
reasoning performance.
}

\begin{table}[htbp]
\centering
\color{rebuttalblue}
\caption{Effect of withholding generated images during
interleaved reasoning. $\Delta$ denotes withheld-image
accuracy minus full-interleaved accuracy (percentage points).}
\label{tab:image_withholding}
\small
\setlength{\tabcolsep}{8pt}
\begin{tabular}{lcccccc}
\toprule
& \multicolumn{3}{c}{Spatial Navigation}
& \multicolumn{3}{c}{Jigsaw} \\
\cmidrule(lr){2-4}
\cmidrule(lr){5-7}
Method & Full & Withheld & $\Delta$
& Full & Withheld & $\Delta$ \\
\midrule
Transfusion
& 26.8 & 21.8 & $-5.0$
& 41.8 & \textbf{39.0} & $-2.8$ \\
Flow Head
& 30.8 & 23.0 & $-7.8$
& 45.5 & 35.5 & $-10.0$ \\
AutoFlow (Ours)
& \textbf{38.8} & \textbf{24.5} & $-14.3$
& \textbf{46.8} & 32.8 & $-14.0$ \\
\bottomrule
\end{tabular}
\end{table}

\subsection{Backbone Scalability}
\label{app:backbone_scalability}

{\color{rebuttalblue}
To evaluate the scalability of AutoFlow, we additionally
train the model with a larger Qwen2.5-3B-Instruct backbone,
compared with the original Qwen2.5-1.5B-Instruct setting.

Under T2I--I2T co-training, scaling the backbone from
1.5B to 3B improves both image generation and understanding.
As shown in Table~\ref{tab:backbone_scalability},
FID decreases by 9.0 points (34.5 to 25.5), while
CIDEr increases by 13.0 points (63.5 to 76.5).
}

\begin{table}[htbp]
\centering
\color{rebuttalblue}
\caption{AutoFlow performance with different backbone sizes
under T2I--I2T co-training.}
\label{tab:backbone_scalability}
\small
\setlength{\tabcolsep}{12pt}
\begin{tabular}{lcc}
\toprule
Backbone & FID $\downarrow$ & CIDEr $\uparrow$ \\
\midrule
Qwen2.5-1.5B & 34.5 & 63.5 \\
Qwen2.5-3B & \textbf{25.5} & \textbf{76.5} \\
\bottomrule
\end{tabular}
\end{table}

{\color{rebuttalblue}
These results demonstrate that AutoFlow remains effective
at a larger backbone scale, achieving improved generation
quality and visual understanding performance.
}

\section{Robot Success versus Sampling Steps}
\label{app:robot_steps}

\begin{figure}[htbp]
\centering
\includegraphics[width=\linewidth]{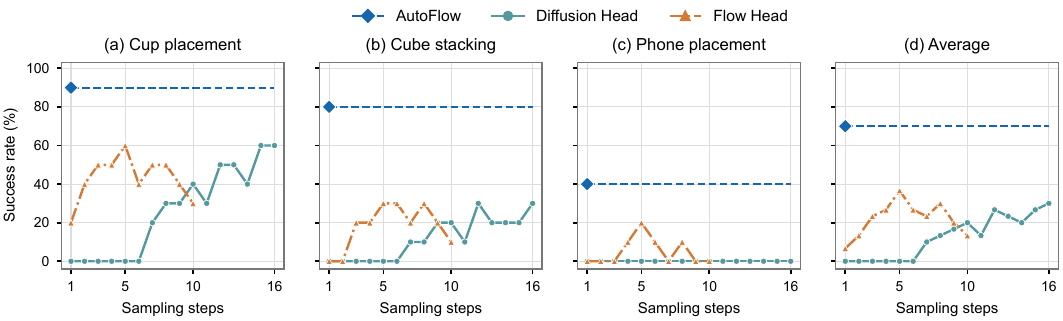}
\caption{Robot success versus sampling steps: (a) cup placement, (b) cube stacking, (c) phone placement, and (d) the mean across tasks. \autoflow is evaluated at one step; dashed horizontal lines show its success rates for reference.}
\label{fig:robot_steps_new}
\end{figure}

Figure~\ref{fig:robot_steps_new} examines how action-head sampling steps affect robot success. This sweep uses 10 rollouts per task; Table~\ref{tab:vla_rollout_new} reports the subsequent evaluation with 30 rollouts per task. The Diffusion Head generally improves with larger sampling budgets, while the Flow Head achieves its highest average success at five steps and then declines. \autoflow achieves the highest success on each task and on average with a single sampling step.

\section{Robot Success Rates and Confidence Intervals}
\label{app:robot_ci_new}
Policies predict continuous action chunks from the backbone state at an \texttt{<ACT>} token, with robot state history injected through \texttt{<STATE>} embeddings. The task order throughout the results is PC (cup), SC (cube stacking), and PP (phone). Each task has 30 evaluation rollouts. Because task sample sizes are equal, the mean of the three task success rates equals the pooled success rate $\hat p=k/n$, with $n=90$. The Diffusion Head succeeds in $17+11+5=33$ rollouts, the Flow Head in $16+13+7=36$, and \autoflow in $26+23+11=60$.

We compute the Wilson interval using $z=1.95996398454$:
\begin{equation}
\frac{\hat p+z^2/(2n)}{1+z^2/n}
\;\pm\;
\frac{z}{1+z^2/n}
\sqrt{\frac{\hat p(1-\hat p)}{n}+\frac{z^2}{4n^2}}.
\end{equation}
This yields [27.4, 47.0]\% for the Diffusion Head, [30.5, 50.3]\% for the Flow Head, and [56.4, 75.5]\% for \autoflow. The intervals summarize the pooled rollout outcomes for these three tasks.

The head-size reductions are $(73.9-52.5)/73.9=28.96\%$ relative to the Diffusion Head and $(73.8-52.5)/73.8=28.86\%$ relative to the Flow Head. Both round to the 29\% reduction reported in the main text.

\section{Additional Conditioning and Input-Noise Analyses}
\label{app:additional_diagnostics}

\subsection{Conditioning Gradients across Diffusion Timesteps}
\label{app:conditioning_timesteps}

Table~\ref{tab:conditioning_timesteps} expands the conditioning-gradient comparison in Table~\ref{tab:mechanistic_new} with measurements at individual diffusion timesteps. Here, $\tau=0$ denotes the noisy end and $\tau=1$ the clean end of the diffusion trajectory. The Diffusion Head's conditioning gradient is smaller near both ends than at the interior timesteps shown, and remains below \autoflow at every sampled timestep.

\begin{table}[htbp]
\centering
\small
\caption{Generation-gradient magnitude on the conditioning representation: the reported overall average and selected diffusion timesteps. \autoflow does not use a diffusion timestep.}
\label{tab:conditioning_timesteps}
\begin{tabular}{lc}
\toprule
Method / timestep & Conditioning-gradient magnitude \\
\midrule
\autoflow & $\mathbf{4.58\times10^{-4}}$ \\
Diffusion Head (average) & $2.27\times10^{-5}$ \\
\midrule
Diffusion Head ($\tau=0.95$) & $1.33\times10^{-5}$ \\
Diffusion Head ($\tau=0.75$) & $3.00\times10^{-5}$ \\
Diffusion Head ($\tau=0.50$) & $2.90\times10^{-5}$ \\
Diffusion Head ($\tau=0.25$) & $2.20\times10^{-5}$ \\
Diffusion Head ($\tau=0.00$) & $1.40\times10^{-5}$ \\
\bottomrule
\end{tabular}
\end{table}

This pattern is consistent with the noise-dependent conditioning trade-off discussed in Section~\ref{sec:diffusion_bottleneck}. Near the clean end, the nearly intact input can support reconstruction with limited reliance on the autoregressive condition. Near the noisy end, little target structure remains in the input. The measurements support weaker conditioning supervision at both ends of the trajectory.

\subsection{Inference-Time Input-Noise Perturbation}
\label{app:input_noise}

We test the hypothesis that diffusion-style backbone training makes Transfusion more tolerant of noisy visual inputs. Without changing model weights, we perturb the input image latents during captioning as $x+\sigma\epsilon$, where $\epsilon\sim\mathcal{N}(0,I)$ and the latents are normalized to unit variance. We evaluate the EMA weights of the 200K-step co-training checkpoints on COCO Karpathy test (5K images), using greedy decoding and \texttt{pycocoevalcap} CIDEr. All other captioning settings remain unchanged.

Noise-level embeddings stay fixed at their clean-input settings: $\tau=1$ for Transfusion and $s=0$ for \autoflow. Thus, the intervention changes the input latents without signaling the perturbation through the noise embedding. During image-generation pretraining, Transfusion's backbone receives inputs across the diffusion trajectory, with $\tau\sim\mathcal{U}(0,1)$, whereas \autoflow uses only lightly perturbed context with $s\leq0.25$. Image-to-text training uses clean inputs for both models.

\begin{table}[htbp]
\centering
\small
\caption{COCO captioning under additive input-latent noise. Parentheses show the percentage of each model's clean-input CIDEr retained, rounded to the nearest integer. Noise-level embeddings remain at their clean-input settings.}
\label{tab:input_noise_cider}
\setlength{\tabcolsep}{5pt}
\begin{tabular}{lcccccc}
\toprule
Noise scale $\sigma$ & 0 & 0.05 & 0.10 & 0.20 & 0.30 & 0.50 \\
\midrule
\autoflow & 63.5 (100\%) & 63.0 (99\%) & 61.6 (97\%) & 53.6 (84\%) & 27.2 (43\%) & 0.7 (1\%) \\
Transfusion & 47.3 (100\%) & 47.7 (101\%) & 47.0 (99\%) & 44.5 (94\%) & 39.7 (84\%) & 18.8 (40\%) \\
\bottomrule
\end{tabular}
\end{table}

\autoflow leads by 16.2 CIDEr on clean inputs and retains higher absolute scores through $\sigma=0.20$. Transfusion is less sensitive to the added noise and overtakes \autoflow at $\sigma=0.30$; at $\sigma=0.50$, it retains 40\% of its clean-input score, compared with 1\% for \autoflow. These results show a trade-off between clean-input captioning performance and robustness to latent corruption, consistent with the models' different exposure to noisy inputs during generation pretraining.

\section{Additional Qualitative Results}
\label{app:additional_qualitative}

\subsection{Downstream Visual Understanding}
\label{app:qualitative_understanding}
\begin{figure}[p]
\centering
\includegraphics[width=\linewidth]{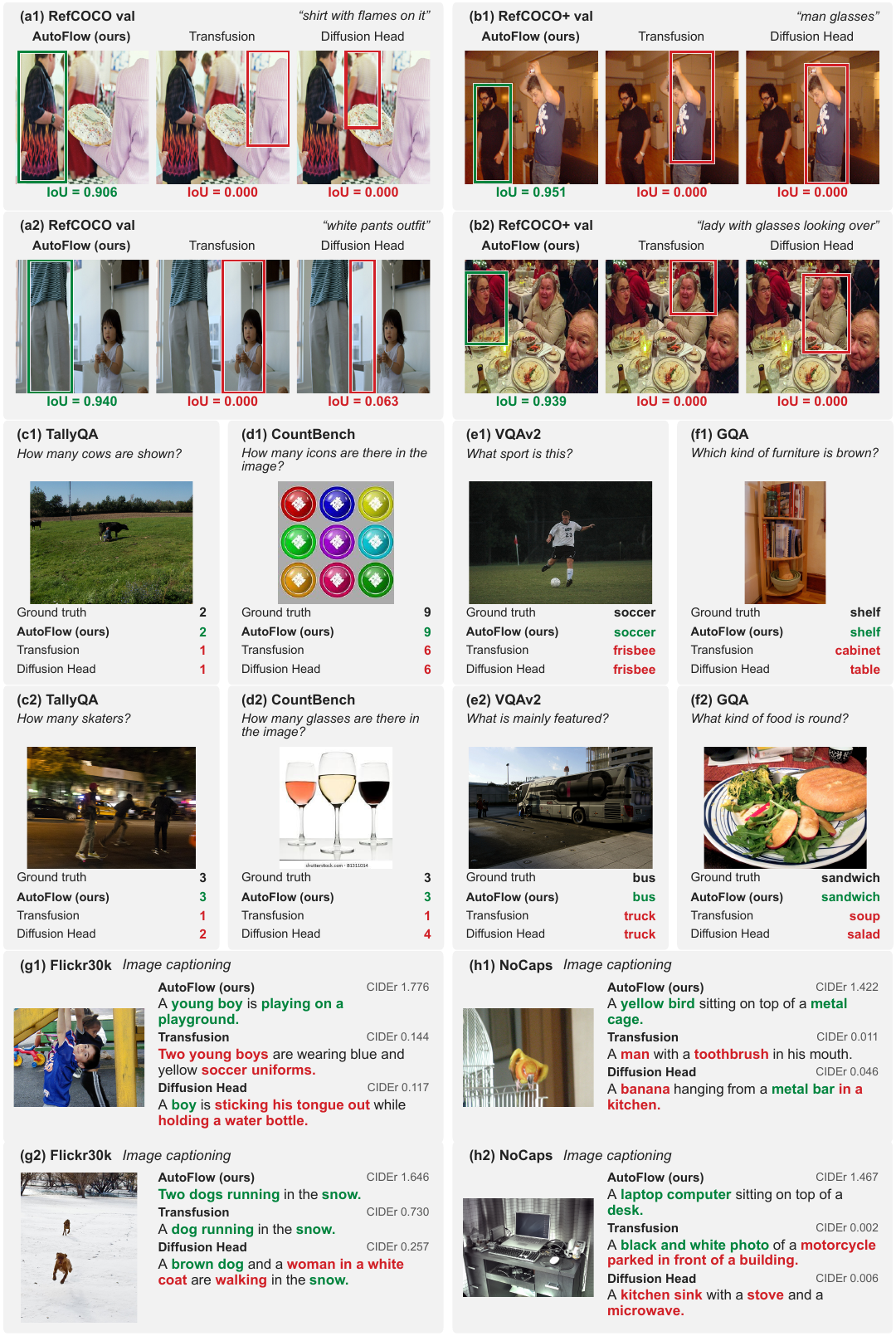}
\caption{Additional downstream understanding examples, with two cases per dataset: (a) RefCOCO, (b) RefCOCO+, (c) TallyQA, (d) CountBench, (e) VQAv2, (f) GQA, (g) Flickr30k, and (h) NoCaps. Green/red marks correct/incorrect predictions or highlighted caption details. Caption scores are per-image CIDEr values from the evaluation export.}
\label{fig:understanding_appendix}
\end{figure}

Figure~\ref{fig:understanding_appendix} supplements Figure~\ref{fig:transfer_new} with sixteen additional examples, two per dataset. We select cases in which \autoflow correctly identifies the target region or answer, or captures caption details missed by the baselines. Images and model outputs are preserved; caption highlights are checked against the images and reference captions.

\subsection{Interleaved Visual Reasoning}
\label{app:qualitative_interleaved}
\begin{figure}[!p]
\centering
\includegraphics[width=\linewidth]{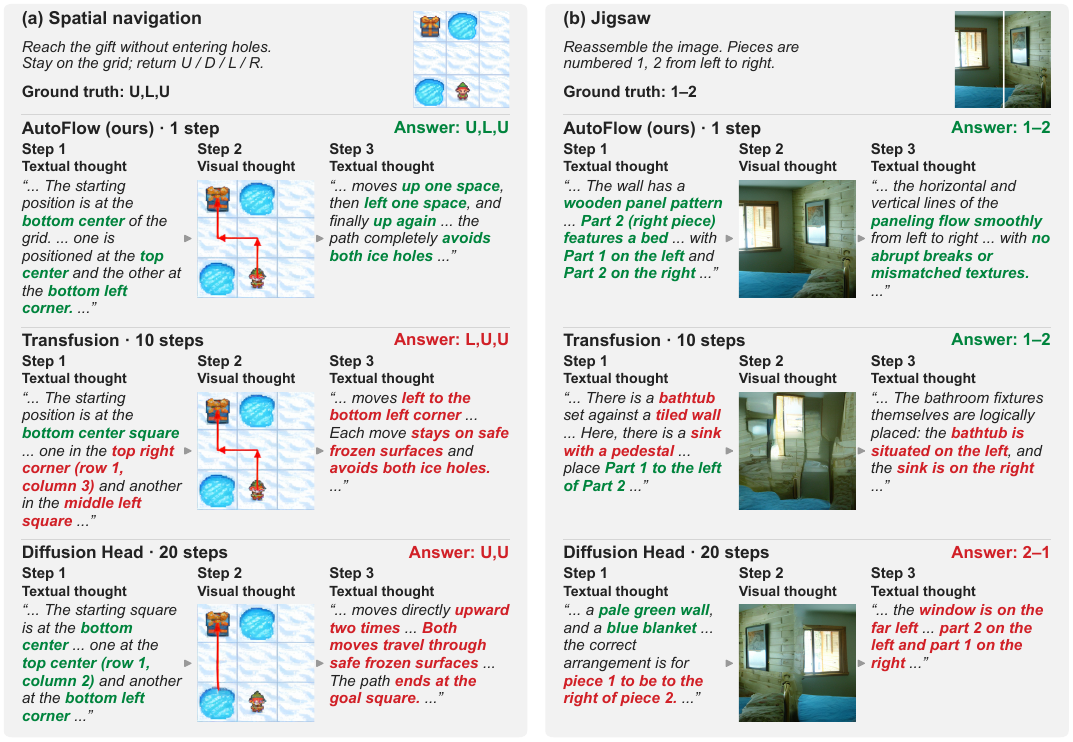}
\caption{Additional interleaved reasoning on (a) navigation and (b) Jigsaw. \autoflow produces the correct path and piece order with consistent displayed reasoning. Transfusion answers Jigsaw correctly but describes nonexistent bathroom fixtures. Green/red marks supported/incorrect textual claims and final answers.}
\label{fig:interleaved_appendix_one}
\end{figure}

\begin{figure}[!p]
\centering
\includegraphics[width=\linewidth]{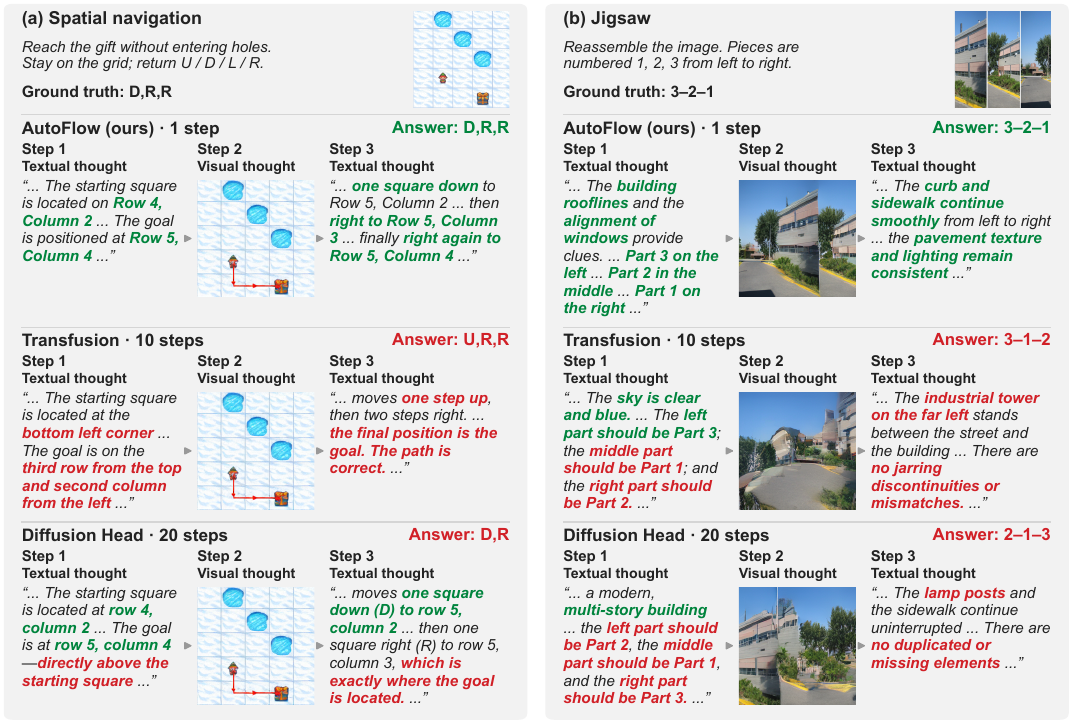}
\caption{Further navigation and Jigsaw examples. \autoflow returns the correct move sequence and reconstructs the piece order, while the baseline answers are incorrect. The visualizations and highlighted excerpts follow the conventions in Figure~\ref{fig:interleaved_appendix_one}.}
\label{fig:interleaved_appendix_two}
\end{figure}

Figures~\ref{fig:interleaved_appendix_one} and~\ref{fig:interleaved_appendix_two} add four examples selected for correct \autoflow answers and clear intermediate images. The displays retain the original text--image--text order. Text excerpts are verbatim, with ellipses marking omissions; highlights assess individual displayed claims against the task input and generated image.

\clearpage

\clearpage

\end{document}